%% file: sgbc_arxiv.tex
\documentclass[letterpaper]{article} % DO NOT CHANGE THIS
\usepackage[preprint]{aaai2027}  % DO NOT CHANGE THIS
\usepackage[hyphens]{url}  % DO NOT CHANGE THIS
\usepackage{graphicx} % DO NOT CHANGE THIS
\usepackage{natbib}  % DO NOT CHANGE THIS AND DO NOT ADD ANY OPTIONS TO IT
\usepackage{caption} % DO NOT CHANGE THIS AND DO NOT ADD ANY OPTIONS TO IT
\usepackage{algorithm}
\usepackage{algpseudocode}
\usepackage{booktabs}
\usepackage{amsmath,amssymb,amsthm}
\usepackage{subcaption}
\usepackage{xcolor}

\DeclareMathOperator{\BR}{BR}

\theoremstyle{plain}
\newtheorem{theorem}{Theorem}
\newtheorem{proposition}[theorem]{Proposition}
\newtheorem{lemma}[theorem]{Lemma}
\newtheorem{corollary}[theorem]{Corollary}
\theoremstyle{definition}

\newtheorem{assumption}[theorem]{Assumption}
\theoremstyle{remark}

\title{SGBC: A Stackelberg Game for Bidding and Charge Correction}
\author{
    Luzhan Yuan,\ Jice Liu,\ Chao Mi,\ Linghui Meng,\ Yi Mao,\\
    Shengsheng Niu,\ Xin Zhu,\ Jie He,\ Zhangang Lin,\ Ching Law
}
\affiliations{
    JD.com, Beijing, China\\
    {\footnotesize
    yuanluzhan.1@jd.com, idealiu\_bupt@163.com, michao3@jd.com,
    menglinghui1@jd.com, maoyi3@jd.com,\\
    niuyshengsheng@jd.com, zhuxin3@jd.com, hejie67@jd.com,
    linzhangang@jd.com, lawching@jd.com}
}

\begin{document}

\maketitle

\begin{abstract}
\input{sections/abstract}
\end{abstract}

\section{Introduction}
\input{sections/introduction}

\section{Related Work}
\input{sections/related_work}

\section{Method}
\input{sections/method}

\section{Experiments}
\input{sections/experiments}

\section{Conclusion}

\input{sections/conclusion}

\bibliography{sgbc_references}

% ---------------------------------------------------------------------------
% Supplementary material, merged into the same document for the arXiv version.
% The AAAI submission format compiles it as a separate file; here the appendix
% follows the references instead, so the paper is a single self-contained
% submission.  Independent S-prefixes are kept, and every counter is reset
% before the appendix, so the numbering matches the standalone supplementary
% PDF exactly (Theorem S1, Equation S1, ...).
% ---------------------------------------------------------------------------
\appendix
\raggedbottom
\renewcommand{\thetheorem}{S\arabic{theorem}}
\renewcommand{\theequation}{S\arabic{equation}}
\renewcommand{\thefigure}{S\arabic{figure}}
\renewcommand{\thetable}{S\arabic{table}}
\renewcommand{\thealgorithm}{S\arabic{algorithm}}
\setcounter{theorem}{0}
\setcounter{equation}{0}
\setcounter{figure}{0}
\setcounter{table}{0}
\setcounter{algorithm}{0}

\section*{Supplementary Material}
\input{sections/appendix}
\end{document}

%% file: sections/abstract.tex
In auto-bidding systems, campaign-level objectives must be translated into impression-level bids while meeting cumulative delivery constraints. Since past delivery cannot be changed, a bid-only controller must use each bid both to reflect the value of the current impression and to correct accumulated constraint violations. This dual role creates dynamic entanglement, potentially degrading allocation efficiency. While post-auction charge correction can decouple these functions, its welfare implications and joint optimization with bidding remain underexplored. To address this, we develop a trajectory-level dynamic liquid welfare framework for bounded causal correction, deriving a finite-horizon performance guarantee. Furthermore, we formulate the strategic interaction between bidding and correction as a \textbf{S}tackelberg \textbf{G}ame for \textbf{B}idding and \textbf{C}harge correction (\textbf{SGBC}), where bidding acts as the leader and correction as the follower. For practical policy optimization, we propose BR-SGBC, a best-response procedure that integrates supervised leader warm-starting, follower optimization against a frozen leader and trust-region leader updates. Offline experiments show that BR-SGBC outperforms the strongest baseline in most dataset settings, while  online A/B test yields statistically significant gains in platform revenue and social welfare.

%% file: sections/introduction.tex
% introduction

Auto-bidding is widely used to manage advertising campaigns in search, social media, and e-commerce markets~\cite{onlineAD,RTB1,RTB2,AutoBiddingSurvey}. Advertisers specify campaign-level objectives, such as maximizing conversions under target cost-per-acquisition (CPA) or return-on-ad-spend (ROAS) constraints, and the system maps them to impression-level bids. A structural difficulty arises because campaign constraints accumulate over delivery period, but bid can affect only current and future allocations, never past delivery. A bid-only controller must therefore use the same action both to express the current impression's value and to compensate for accumulated constraint mismatch. For example, early overspending may suppress subsequent bids and cause the system to miss high-value impressions. We refer to this coupling as dynamic entanglement. It obscures bidding semantics and can reduce allocation efficiency over the campaign trajectory\cite{meng2026jdbp}.

Previous research has introduced post-auction charge correction~\cite{meng2026jdbp}, but leaves its theoretical welfare efficiency unexplored and provides neither a systematic analytical framework nor a principled policy-optimization approach. Moreover, existing welfare analyses largely model bids as static functions of value~\cite{AggarwalAutobidding,Mehta2022Rand,Liaw2023NonTruthful}, but practical reinforcement-learning and generative policies depend on evolving delivery history~\cite{jin2018marl,USCB,AIGB,CBD,GAS,GAVE}. To address these limitations, we therefore define trajectory-level dynamic liquid welfare against a hindsight benchmark under the same constraints and correction limits. We then derive a finite-horizon bound whose correction-dependent penalty separates realized residual mismatch, correction budget, and prediction error. The bound characterizes when residual-mismatch reduction yields a tighter guarantee than bid-only control.

The welfare analysis motivates charge correction but does not prescribe how to optimize it jointly with bidding. The attainable residual depends on the trajectory induced by bidding, while bidding should anticipate how correction will respond. Although both modules belong to one auto-bidding system, their distinct objectives, sequential information sets, and decision times induce a leader--follower structure. We formalize this structure as \textbf{SGBC}, a \textbf{S}tackelberg \textbf{G}ame for \textbf{B}idding and \textbf{C}harge correction. The correction follower observes the post-auction outcome and minimizes residual constraint loss; the bidding leader optimizes long-horizon acquired-traffic value in anticipation of this response. 

SGBC provides a game-theoretic framework for characterizing the interaction between bidding and charge-correction policies but not a practical bidding and charge correction policy optimization method. Moreover, cold-start trajectories, inaccurate follower responses, and instability from joint updates challenge the practical deployment of SGBC. To bridge the gap between the SGBC formulation and practical auto-bidding, we propose \textbf{BR-SGBC}, a best-response procedure. BR-SGBC addresses these challenges through supervised leader warm-starting, follower optimization against a frozen leader, and trust-region leader updates interleaved with follower refreshes, followed by terminal follower realignment.

We evaluate BR-SGBC on both offline benchmark AuctionNet and online e-commerce advertising platform. In offline environment, BR-SGBC outperforms the strongest baseline in nine of ten dataset settings. In a seven-day online A/B test, it yields statistically significant lifts of 1.52\% in platform revenue and 1.02\% in social welfare. Further ablation studies examine the contributions of charge correction, Stackelberg modeling, best-response optimization and designs of BR-SGBC.

Our contributions are three-fold:
\begin{itemize}
    \item \textbf{A trajectory-level welfare characterization of bounded charge correction.}
    We formalize a bounded and causal post-auction correction and derive a finite-horizon dynamic liquid-welfare guarantee that isolates realized residual mismatch, correction magnitude, and correction-prediction error. The bound characterizes when residual reduction tightens the corresponding bid-only guarantee.

    \item \textbf{A Stackelberg game for bidding and charge correction.}
    We formulate SGBC to capture the modules' distinct objectives, sequential information sets, and conditional dependence. We establish the existence of an optimistic Stackelberg equilibrium.

    \item \textbf{Best-response for SGBC.}
    We develop BR-SGBC by combining supervised bidding warm-starting, trust-region leader updates, and a terminal follower-response phase. Offline experiments show that BR-SGBC outperforms the strongest baseline in nine of ten settings, while a seven-day online A/B test demonstrates statistically significant gains in platform revenue and social welfare.
\end{itemize}

%% file: sections/related_work.tex
% Related work is organized around the paper's three technical layers:
% dynamic constrained bidding, post-auction correction, and response-based
% Stackelberg learning.

\subsection{Sequential Auto-Bidding and Dynamic Welfare}

Auto-bidding under aggregate budget, CPA, and return-on-spend constraints has been studied through online allocation, primal--dual pacing, and learning-based control. Dual mirror-descent methods update resource prices from realized consumption and obtain sublinear regret against hindsight allocation benchmarks~\cite{balseiro2020dual}. Online bidding algorithms extend this approach to RoS and joint budget--RoS constraints~\cite{feng2023online}, while recent work compares decoupled and coupled budget/ROS pacing controllers~\cite{balseiro2024field}. In production-oriented systems, reinforcement-learning and generative policies instead map auction context and delivery history directly to bid actions~\cite{jin2018marl,USCB,AIGB,GAS,GAVE}. General constrained policy optimization similarly optimizes a single policy against cumulative reward and cost criteria~\cite{achiam2017cpo}. Despite different solvers, these approaches primarily route constraint feedback through future bids or pacing multipliers.

The welfare literature spans both static equilibrium analysis and dynamic learning trajectories. Foundational auto-bidding results characterize equilibrium liquid welfare for constrained value maximizers and study how auction design, boosts, and randomization affect worst-case efficiency~\cite{AggarwalAutobidding,deng2021towards,Mehta2022Rand,Liaw2023NonTruthful}. Complementary dynamic work establishes liquid-welfare and regret guarantees for repeated budget pacing, sequential budgeted auctions, and autobidders with joint budget and ROI constraints, often without requiring convergence of the bidding dynamics~\cite{gaitonde2023pacing,fikioris2023liquid,lucier2024autobidders}.These works analyze welfare and constraint control along bidding trajectories. We instead evaluate a bidding--correction policy against a hindsight benchmark subject to the same correction limits and derive a finite-horizon bound expressed through residual mismatch, correction magnitude, and correction-prediction error. This yields a policy-level trajectory guarantee distinct from equilibrium Price of Anarchy and standard bidding-regret analyses.

\subsection{Post-Auction Charge Correction}

Prior work proposes a joint learning method that combines bidding with additive post-auction charge correction, using a memoryless return-to-go, trajectory augmentation, and preference optimization to separate future value acquisition from historical constraint compensation~\cite{meng2026jdbp}. Despite its empirical results, the treatment of charge correction remains primarily methodological: it neither establishes a welfare-efficiency guarantee for the correction mechanism nor provides a principled framework for analyzing and jointly optimizing bidding and correction policies. Building on this correction interface, we investigate how correction alters dynamic-welfare guarantees, when it tightens the corresponding bid-only lower bound, and how it can be modeled and audited as a conditional response to bidding. Related work on pre- and post-auction discounts characterizes their outcome and equilibrium relationships in first-price auctions, but does not consider learned charge correction as a controller for cross-temporal constraints~\cite{alcobendas2024discounts}.

Dynamic mechanism design provides a broader precedent for moving intertemporal adjustment into payments. Bank-account mechanisms use an auxiliary balance to summarize past transfers and coordinate future allocation and payment decisions~\cite{Mirrokni2016BankAccount,Mirrokni2018NonClairvoyant}; credit-account mechanisms similarly modify cost-per-action payments to obtain dynamic incentive and ex-post individual-rationality guarantees~\cite{Shen2018CPA}. These mechanisms redesign allocation or payment rules primarily for revenue and incentive objectives. Our setting instead keeps the base auction allocation fixed conditional on the submitted bids and applies a bounded correction after the auction. Because anticipated correction may still affect future bids and allocations, we do not claim to inherit the incentive guarantees of the underlying auction.

\subsection{Stackelberg Policy Learning}
Existing Stackelberg learning methods differentiate through or approximate the follower response, including implicit dynamics, bilevel and Stackelberg actor--critic methods, and response-oracle frameworks ~\cite{fiez2020implicit,zhang2020bilevelac,zheng2022stackelbergac,bai2021sample,gerstgrasser2023oracles}. Their guarantees typically rely on differentiable or structured responses, or access to an accurate response oracle. Our setting differs by coupling a pre-auction bidding policy with a post-auction correction policy over sequential delivery trajectories, motivating a leader--follower formulation for their conditional interaction.
% In SGBC, the follower is a full-horizon correction policy with a generally set-valued response correspondence. BR-SGBC therefore treats the inner RL method as an approximate response oracle and restricts leader movement while that response is reused.

% The challenger audit is related to response-oracle and empirical exploitability methods, which train approximate best responses to expose profitable deviations in large games~\cite{lanctot2017psro,timbers2022exploitability}. Such learned responses provide evidence of exploitability but do not certify a global best response. BR-SGBC uses challengers only as an empirical stopping and diagnostic device, followed by trust-region leader updates and a terminal follower re-audit. Its theoretical statement is correspondingly conditional: rather than claiming unconditional convergence, the certificate decomposes function-approximation, audit-generalization, tie-breaking, and leader-optimization errors for the returned bidding--correction pair.

%% file: sections/method.tex
% Main-paper Method structure under the AAAI seven-page limit:
% 1) correction mechanism and its welfare implication;
% 2) SGBC as the conditional leader--follower formulation;
% 3) BR-SGBC as the practical response-based solver.
%
% TODO(theory-followup): Revisit and correct the complete dynamic-welfare
% framework and proofs.  In the current weak-connection presentation, the
% welfare analysis motivates the residual-loss objective but does not provide
% an unconditional guarantee for an arbitrary learned bidding policy.

\begin{figure*}[t]
    \centering
    \includegraphics[width=\textwidth]{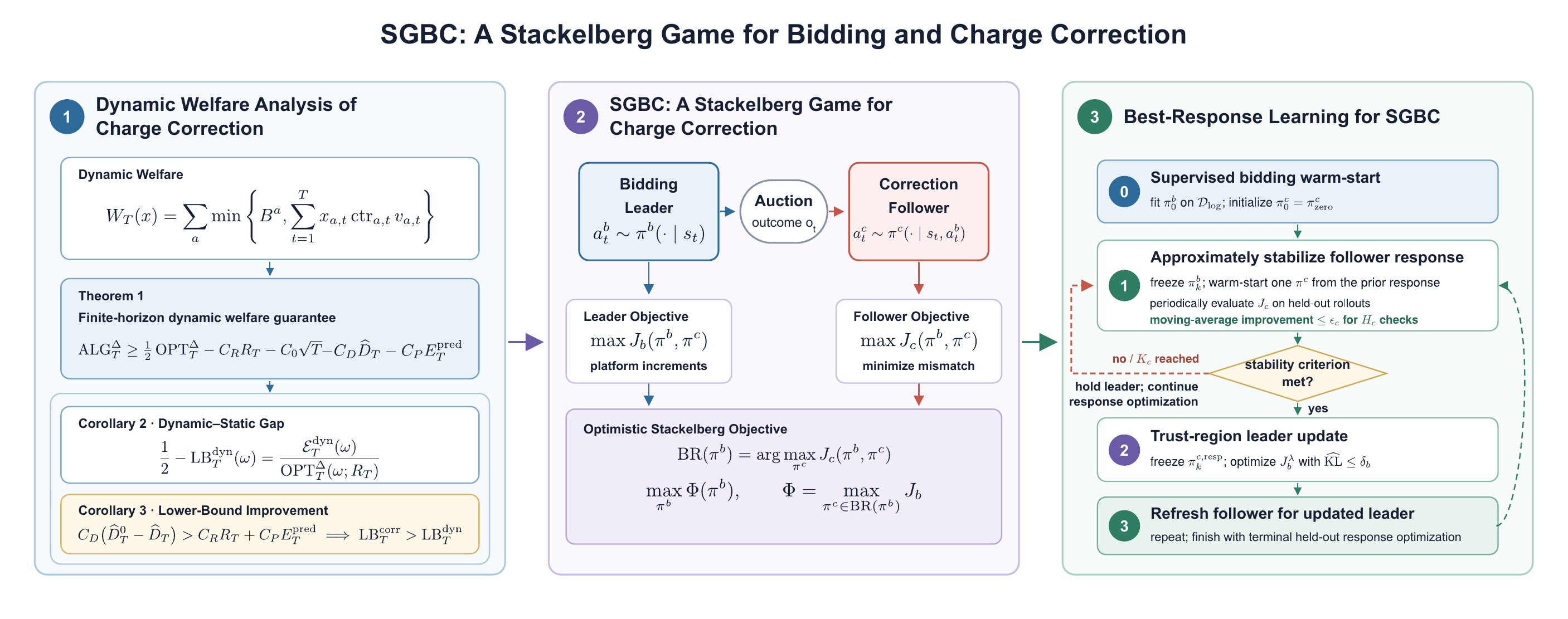}
    \caption{Overview of SGBC. Welfare-compatible analysis isolates residual mismatch and motivates the follower loss; SGBC models the conditional bidding--correction interaction; and BR-SGBC combines a supervised bidding warm-start with converged follower-response optimization, trust-region leader updates, and terminal response refresh.}
    \label{fig:method-overview}
\end{figure*}

As illustrated in Fig.~\ref{fig:method-overview}, we first analyze the dynamic-welfare implications of bounded post-auction charge correction, then formulate its conditional interaction with bidding as SGBC, and finally develop BR-SGBC for practical response-based policy optimization.

\subsection{Dynamic Welfare Analysis of Charge Correction}
Prior work introduced post-auction charge correction as an empirical learning mechanism, but did not theoretically characterize its welfare-efficiency implications or provide a principled account of the sequential interaction between bidding and correction policies~\cite{meng2026jdbp}. More broadly, existing welfare analyses typically model bids as static functions of valuations and do not incorporate the history-dependent decisions induced by evolving delivery states~\cite{AggarwalAutobidding,Mehta2022Rand,Liaw2023NonTruthful}. 

To address these limitations, we formulate welfare over complete delivery trajectories to evaluate the welfare efficiency of charge correction. Let $\omega=(\omega_1,\ldots,\omega_T)$ denote the complete sequence of auction primitives, and let $\pi$ be an online bidding--correction policy. On trajectory $\omega$, policy $\pi$ induces an allocation sequence $x^\pi(\omega)$ and a post-auction correction sequence $r^\pi(\omega)$, where $x_{a,t}\in\{0,1\}$ indicates whether advertiser $a$ wins at time $t$. Let $B^a$ be its campaign-level welfare cap, $v_{a,t}$ its per-click value, and $\mathrm{ctr}_{a,t}$ the click-through rate. The resulting dynamic liquid welfare is
\begin{equation}
W_T(x)
=
\sum_a\min\left\{B^a,\sum_{t=1}^T
x_{a,t}\,\mathrm{ctr}_{a,t}\,v_{a,t}\right\}.
\label{eq:main-liquid-welfare}
\end{equation}
We write $\mathrm{ALG}_T^\Delta(\pi,\omega;R_T):=W_T(x^\pi(\omega))$ for the welfare realized online. The full-hindsight benchmark is
\begin{equation}
\mathrm{OPT}_T^\Delta(\omega;R_T)
:=
\max_{(x,r)\in\mathcal F^\Delta(\omega;R_T)}W_T(x),
\label{eq:main-opt}
\end{equation}
where $\mathcal F^\Delta(\omega;R_T)$ imposes the same cumulative constraints, correction capacity $\Delta$, and correction-magnitude budget $R_T$ as the online policy.

\paragraph{Definition (Dynamic welfare ratio).}
For the positive-benchmark instance class
$\Omega_T^+:=\{\omega:\mathrm{OPT}_T^\Delta(\omega;R_T)>0\}$, define the trajectory-level ratio and its worst-case dynamic welfare ratio as
\begin{equation}
\begin{aligned}
\rho_T(\pi,\omega;\Delta,R_T)
&:=
\frac{\mathrm{ALG}_T^\Delta(\pi,\omega;R_T)}
{\mathrm{OPT}_T^\Delta(\omega;R_T)},\\
\mathrm{DWR}_T(\pi;\Delta,R_T)
&:=
\inf_{\omega\in\Omega_T^+}\rho_T(\pi,\omega;\Delta,R_T).
\end{aligned}
\label{eq:dynamic-welfare-ratio-main}
\end{equation}
Unlike a static welfare ratio, $\mathrm{DWR}_T$ evaluates a policy over a coupled trajectory: past drift affects current dual variables and bids, while cumulative constraints and correction budgets couple decisions across time. Further feasibility and benchmark details are provided in the supplementary material.

To state the guarantee, we now introduce the analyzed policy class and its trajectory-level error terms. The welfare-compatible primal--dual policy updates its dual state using corrected constraint drift and forms its bid using a pre-auction prediction $\hat r_t$ of the later correction; its componentwise update and bidding rule are given in the supplementary material. Let $d_t$ be the raw constraint drift and let $M_t$ convert the executed correction $r_t$ into the same units. The realized residual mismatch is
\begin{equation}
\widehat D_T(r;\omega):=
\sum_{t=1}^T\lVert d_t-M_tr_t\rVert.
\label{eq:realized-residual}
\end{equation}
We also track $E_T^{\mathrm{pred}}$, the cumulative weighted discrepancy between $r_t$ and $\hat r_t$; its full definition is provided in the supplementary material.

\begin{theorem}[Finite-horizon dynamic welfare guarantee]\label{thm:entangled}
Under the boundedness, correction-feasibility, cumulative payment--value,
and amortized critical-price conditions stated in the supplementary
material, the realized trajectory of the welfare-compatible primal--dual
policy satisfies
\begin{equation}
\begin{aligned}
\mathrm{ALG}_T^\Delta \geq{}&
\frac{1}{2}\,\mathrm{OPT}_T^\Delta
-C_RR_T-C_0\sqrt T\\
&-C_D\widehat D_T-C_PE_T^{\mathrm{pred}},
\end{aligned}
\label{eq:entangled-bound}
\end{equation}
where $C_R,C_0,C_D,C_P>0$ depend on the boundedness and charging parameters.
\end{theorem}

\begin{corollary}[Dynamic loss relative to the static ratio]
\label{cor:dynamic-static-gap}
Let $\pi^0$ denote the dynamic policy with the feasible zero-correction sequence $r_t=\hat r_t=0$, and let $\widehat D_T^0(\omega)$ be its realized mismatch. For every $\omega\in\Omega_T^+$, define
\begin{equation}
\mathcal E_T^{\mathrm{dyn}}(\omega)
:=C_0\sqrt T+C_D\widehat D_T^0(\omega).
\label{eq:dynamic-error}
\end{equation}
Then
\begin{equation}
\rho_T(\pi^0,\omega;\Delta,R_T)
\geq
\underbrace{\frac{1}{2}
-\frac{\mathcal E_T^{\mathrm{dyn}}(\omega)}
{\mathrm{OPT}_T^\Delta(\omega;R_T)}}
_{\displaystyle \mathrm{LB}_T^{\mathrm{dyn}}(\omega)}.
\label{eq:dynamic-only-bound}
\end{equation}
Hence the gap between the static $1/2$ certificate and the finite-horizon dynamic certificate is
\begin{equation}
\frac{1}{2}-\mathrm{LB}_T^{\mathrm{dyn}}(\omega)
=
\frac{\mathcal E_T^{\mathrm{dyn}}(\omega)}
{\mathrm{OPT}_T^\Delta(\omega;R_T)}.
\label{eq:dynamic-static-gap}
\end{equation}
If the displayed error is uniformly bounded by $\varepsilon_T^{\mathrm{dyn}}$ over $\Omega_T^+$, then $\mathrm{DWR}_T(\pi^0;\Delta,R_T)\geq 1/2-\varepsilon_T^{\mathrm{dyn}}$.
\end{corollary}

\begin{corollary}[Lower-bound improvement from charge correction]
\label{cor:correction-improvement}
Use the same benchmark $\mathrm{OPT}_T^\Delta(\omega;R_T)$ to compare $\pi^0$ with a corrected dynamic policy $\pi^{\mathrm{corr}}$. Define its aggregate error as
\begin{equation}
\mathcal E_T^{\mathrm{corr}}(\omega)
:=C_RR_T+C_0\sqrt T+C_D\widehat D_T(\omega)
+C_PE_T^{\mathrm{pred}}(\omega).
\label{eq:corrected-error}
\end{equation}
Theorem~\ref{thm:entangled} then gives
\begin{equation}
\mathrm{LB}_T^{\mathrm{corr}}(\omega)
=
\frac{1}{2}
-\frac{\mathcal E_T^{\mathrm{corr}}(\omega)}
{\mathrm{OPT}_T^\Delta(\omega;R_T)}.
\label{eq:corrected-ratio-bound}
\end{equation}
Moreover,
\begin{equation}
\mathrm{LB}_T^{\mathrm{corr}}(\omega)
-\mathrm{LB}_T^{\mathrm{dyn}}(\omega)
=
\frac{\mathcal E_T^{\mathrm{dyn}}(\omega)
-\mathcal E_T^{\mathrm{corr}}(\omega)}
{\mathrm{OPT}_T^\Delta(\omega;R_T)}.
\label{eq:correction-lower-bound-gain}
\end{equation}
Therefore, whenever correction is effective in the sense that
\begin{equation}
C_D\bigl(\widehat D_T^0(\omega)-\widehat D_T(\omega)\bigr)
>C_RR_T+C_PE_T^{\mathrm{pred}}(\omega),
\label{eq:effective-correction-condition}
\end{equation}
the corrected dynamic welfare-ratio lower bound is strictly higher than the dynamic-only lower bound. The corresponding worst-case DWR certificate is also strictly higher if the normalized improvement is uniformly positive, i.e., if the infimum over $\Omega_T^+$ of the right-hand side of Eq.~\eqref{eq:correction-lower-bound-gain} is positive.
\end{corollary}
The supplementary material provides the detailed proof.
% The supplementary material gives the full setup, proof, and asymptotic corollaries. Importantly, Theorem~\ref{thm:entangled} analyzes a welfare-compatible primal--dual policy class. We next use its correction-dependent terms to define a bound-aligned SGBC specialization before introducing the more general production formulation.

\subsection{SGBC: A Stackelberg Game for Bidding and Charge Correction}
Theorem~\ref{thm:entangled} provides a finite-horizon welfare guarantee for a welfare-compatible primal--dual policy, while Corollary~\ref{cor:correction-improvement} characterizes when charge correction improves its certified lower bound. In large-scale advertising systems, the prescribed dual update and bidding rule can be restrictive. We therefore introduce SGBC as a more general policy-level formulation allowing bidding and correction to be parameterized by neural networks. This generalization is motivated by the welfare analysis but does not automatically inherit its guarantee. The leader--follower structure follows from the conditional dependence and operational order of the two decisions. Bidding determines the allocation and payment trajectory and therefore affects the residual mismatch attainable by correction. Moreover, bidding acts before the auction using delivery history and auction context, whereas settlement-side correction additionally observes the realized allocation and base charge. These distinct decision times, information sets, and operational objectives motivate SGBC as a conditional leader--follower model for two modules within the auto-bidding system.

\paragraph{Definition (SGBC).}
SGBC is a Stackelberg game
\begin{equation}
\mathcal G_{mathrm{SGBC}}
:=(\mathcal S,\mathcal A_b,\mathcal A_c,
\Pi_b,\Pi_c,P,J_b,J_c),
\label{eq:sgbc-game}
\end{equation}
where $\mathcal S$ is the state space, $\mathcal A_b$ and $\mathcal A_c$ are the bidding and correction action spaces, and $P$ is the trajectory transition kernel induced jointly by the environment and auction. The admissible policy classes are $\Pi_b$ and $\Pi_c$. At time $t$, the bidding leader first selects
\begin{equation}
a_t^b\sim\pi^b(\cdot\mid s_t),
\qquad \pi^b\in\Pi_b.
\label{eq:leader-action}
\end{equation}
After the auction produces the post-auction observation $o_t$, including the allocation and base charge, the correction follower selects
\begin{equation}
a_t^c\sim
\pi^c(\cdot\mid s_t,a_t^b,o_t),
\qquad \pi^c\in\Pi_c,
\label{eq:follower-action}
\end{equation}

where $a_t^c$ induces a feasible realized correction $r_t$.
In our implementation, the abstract feasible correction set $\mathcal R_t(\Delta)$ includes the bounded action
\begin{equation}
\widetilde p_t=p_t(1-a_t^c),
\qquad |a_t^c|\leq\delta_c,
\label{eq:main-multiplicative-correction}
\end{equation}
where $\delta_c$ controls the per-step relative correction capacity, while $\Delta$ indexes the full feasible correction set used in the theoretical analysis. Under this parameterization, $r_t=p_t-\widetilde p_t=p_ta_t^c$.

The leader maximizes the liquid welfare, while the follower minimizes correction loss $\ell_t^{\mathrm{corr}}:=\lVert d_t-M_tr_t\rVert + \lambda_r\|r_t\|$:
\begin{align}
J_b(\pi^b,\pi^c)
&=\mathbb E\!\left[W_T\bigl(x^{\pi^b,\pi^c}\bigr)\right],\\
J_c(\pi^b,\pi^c)
&=-\mathbb E\!\left[\sum_{t=1}^T
\ell_t^{\mathrm{corr}}\right],
\end{align}
where $W_T(x):=\sum_a\min\bigl\{B^a,\,\sum_{t=1}^T x_{a,t}\,\mathrm{ctr}_{a,t}\,v_{a,t}\bigr\}$ is the liquid welfare.
The follower objective is the policy-level counterpart of reducing Eq.~\eqref{eq:realized-residual}. The two objectives reflect the functional separation identified by the welfare analysis. The leader maximizes the trajectory-level liquid
welfare. The follower reduces the realized residual mismatch while penalizing correction usage $U_T(r)=\sum_t\|r_t\|$, thereby avoiding excessive charge adjustments. We exclude $E_T^{\mathrm{pred}}$ from the follower objective because it depends jointly on the pre-auction prediction and the post-auction
correction, rather than on the follower alone.

\begin{align}
\BR(\pi^b)
&:=\arg\max_{\pi^c\in\Pi_c}J_c(\pi^b,\pi^c),
\label{eq:br}\\
\Phi(\pi^b)
&:=\max_{\pi^c\in\BR(\pi^b)}J_b(\pi^b,\pi^c).
\label{eq:leader-value}
\end{align}

An optimistic Stackelberg equilibrium is a pair $(\pi^{b,*},\pi^{c,*})$ satisfying
\begin{equation}
\begin{aligned}
\pi^{b,*}
&\in\arg\max_{\pi^b\in\Pi_b}\Phi(\pi^b),\\
\pi^{c,*}
&\in\arg\max_{\pi^c\in\BR(\pi^{b,*})}
J_b(\pi^{b,*},\pi^c).
\end{aligned}
\label{eq:sgbc-equilibrium}
\end{equation}
Existence conditions are deferred to the supplementary material.

\subsection{Best-Response Learning for SGBC}
SGBC characterizes the bidding and charge correction interaction theoretically, but translating it into a practical optimizer for high-dimensional sequential auto-bidding is nontrivial. Existing Stackelberg learning methods like bilevel RL, response-oracle optimization~\cite{zhang2020bilevelac,zheng2022stackelbergac,gerstgrasser2023oracles} face two challenges when applied here: (i) a cold-start leader generates unrealistic traffic trajectories; (ii) unrestricted joint updates create a moving-target problem where the traffic distribution shifts before the follower converges.

We address these with BR-SGBC, a warm started response optimization procedure. Supervised bidding initialization provides a realistic traffic distribution before correction learning begins. The leader is then frozen while the follower is optimized until its validation objective stabilizes, reducing the error induced by an insufficiently optimized response. Trust-region leader updates limit subsequent distribution shift, after which the follower is refreshed. A terminal follower phase aligns the returned pair with the final leader policy.

\paragraph{Supervised bidding warm-start.}
Let $\mathcal D_{\mathrm{log}}$ contain samples $z_t=(s_t,b_t^{\mathrm{ref}})$, where $b_t^{\mathrm{ref}}$ is produced by a historical controller or teacher. Define
\begin{equation}
\widehat{\mathcal L}_{\mathrm{sup}}(\pi^b)
:=
\widehat{\mathbb E}_{z_t\sim\mathcal D_{\mathrm{log}}}
\!\left[\ell_{\mathrm{sup}}
(\pi^b(s_t),b_t^{\mathrm{ref}})\right].
\label{eq:bid-supervised-loss}
\end{equation}
We initialize
\begin{equation}
\pi_0^b
\in\arg\min_{\pi^b\in\Pi_b}
\widehat{\mathcal L}_{\mathrm{sup}}(\pi^b),
\qquad
\pi_0^c=\pi_{\mathrm{zero}}^c.
\label{eq:bid-warm-start}
\end{equation}
The supervised stage supplies a behaviorally meaningful trajectory distribution without pre-training the correction follower. Starting from $\pi_0^c=\pi_{\mathrm{zero}}^c$, we freeze $\pi_0^b$ and learn the first correction response on trajectories induced by the warm-started leader.

\paragraph{Follower response optimization.}
At outer round $k$, we freeze the bidding leader $\pi_k^b$ and optimize a single correction-follower network with respect to
$J_c(\pi_k^b,\pi^c)$. The follower is initialized from the response obtained in the previous outer round and is updated while the leader remains fixed. We periodically evaluate the follower objective on held-out rollouts and terminate the inner loop when its moving-average improvement remains below a threshold $\epsilon_c$ for $H_c$ consecutive evaluations. We denote the resulting policy by $\pi_k^{c,\mathrm{resp}}$ and use it as the approximate response to $\pi_k^b$. If the convergence criterion is not met within the maximum inner-loop budget $K_c$, the leader is not updated and follower optimization continues in the next outer round.
% \begin{equation}
% \left|
% \overline J_{a,\ell}
% -
% \overline J_{a,\ell-1}
% \right|
% \le \epsilon_c
% \quad
% \text{for } H_c \text{ consecutive evaluations},
% \label{eq:follower-convergence}
% \end{equation}

\paragraph{Trust-region leader update and response refresh.}
After freezing the approximately converged response $\pi_k^{c,\mathrm{resp}}$, the leader performs a small number of updates using
\begin{align}
J_b^\lambda(\pi^b,\pi^c)
&:=J_b(\pi^b,\pi^c)
-\lambda\,\mathbb E\!\left[\sum_{t=1}^T
\gamma^{t-1}\ell_t^{\mathrm{viol}}\right],
\label{eq:leader-regularized}\\[-0.2em]
&\text{s.t.}\quad
\widehat{\mathrm{KL}}(\pi_{\mathrm{cand}}^b,\pi_k^b)
\le \delta_b.
\label{eq:leader-trust-region}
\end{align}
The violation term discourages leader updates whose induced drift may exceed correction capacity, while the trust region limits the distribution shift from the leader against which the follower was optimized. After an accepted leader update, BR-SGBC refreshes the follower against the new leader. A final response-optimization phase aligns the returned correction policy with the final bidding policy. The complete pseudocode is provided in the supplementary material.

These modifications improve optimization stability but do not by themselves certify a global best response: the warm-start changes only the initialization, and stabilization of a single follower's training objective does not establish global response optimality. The result is therefore conditional on the response and optimization quality achieved after the terminal follower refresh.

% \begin{theorem}[Conditional BR-SGBC error decomposition]
% \label{thm:approx-se}
% Under terminal function-approximation, audit-generalization, optimistic tie-breaking, and leader-optimization conditions detailed in the supplementary material, the returned pair satisfies
% \begin{equation}
% \begin{aligned}
% \mathrm{Gap}(\hat\pi^b,\hat\pi^c)
% \leq{}&C_1\epsilon_{\mathrm{approx}}
% +C_2(\epsilon_{\mathrm{BR}}+\epsilon_{\mathrm{eval}})\\
% &+C_3\epsilon_{\mathrm{tie}}+C_4\epsilon_{\mathrm{opt}}.
% \end{aligned}
% \label{eq:approx-bound}
% \end{equation}
% where $C_1,\ldots,C_4>0$ depend on value-function smoothness and horizon-dependent error propagation.
% \end{theorem}
% The full gap definition, terminal-quality assumption, proof, transition complexity, and serving cost are given in the supplementary material; Theorem~\ref{thm:approx-se} is an error decomposition, not an unconditional convergence guarantee.

%% file: sections/experiments.tex
Our evaluation is organized around three questions that mirror the claims of the paper:
\begin{itemize}
    \item \textbf{RQ1 (Overall effectiveness):} Does BR-SGBC improve platform value while satisfying advertiser constraints across different budget levels and traffic sparsity settings?
    \item \textbf{RQ2 (Correction mechanism):} Compared with zero correction, does learned charge correction improve dynamic liquid welfare over the delivery episode?
    \item \textbf{RQ3 (Stackelberg modeling and solver design):} Does explicit leader--follower optimization outperform alternative optimization structures under matched architectures?
\end{itemize}

\subsection{Experimental Setup}

We evaluate on AuctionNet~\cite{AuctionNet}, a large-scale public advertising benchmark with approximately 500,000 impression opportunities per period. We use two settings: AuctionNet-Standard and AuctionNet-Sparse, which reduces conversion density. For each setting, we vary the available budget from $50\%$ to $150\%$ of its nominal level. Moreover, we report a production A/B test on a leading e-commerce platform.

To evaluate overall effectiveness (RQ1), we consider two complementary groups of baselines. First, we select classic and strongest-performing bid-only methods across different methodological categories, including USCB~\cite{USCB}, BCQ~\cite{BCQ}, Decision Transformer (DT)~\cite{DT}, GRAD~\cite{GRAD} and GAVE~\cite{GAVE}. Second, we include JD-BP~\cite{meng2026jdbp}, which further performs billing correction after bidding, thereby enabling a more direct comparison with the complete BR-SGBC framework. 

To isolate the effects of charge correction, the leader--follower formulation, and the best-response solver (RQ3), we further compare five matched structural variants: (1) Bid-Only: only the bidding policy is available, no post-auction correction action is used. (2)Separated: the bidding and correction modules are optimized independently. (3)Joint-RL: bidding and correction are optimized simultaneously under a flat joint objective. (4)Alt-1: the follower and leader alternate one update at a time under their respective objectives, but the leader may update before the follower approaches a best response. (5) No Warm: supervised warm-starting of the bidding leader is removed, and the leader is instead randomly initialized, while all other BR-SGBC components and training settings are retained. 

Unless otherwise specified, we optimize all trainable components with Adam, warm-start the bidding policy for 10,000 behavioral-cloning steps, and set the correction bound in Eq.~\eqref{eq:main-multiplicative-correction} to $\delta_c=0.6$. Complete architecture and training details are provided in the supplementary material.

We further investigate two key components of BR-SGBC: the policy backbone and the reinforcement learning algorithm. For the policy backbone, we compare an MLP with a sequence-modeling variant of Transformer similar to Decision Transformer (DT)~\cite{DT}. 
Since the return-to-go (RTG) required by the original DT is unavailable during reinforcement learning, we remove the RTG token and directly optimize the resulting DT-based policy. For policy optimization, we compare two representative algorithms, PPO~\cite{PPO} and GRPO~\cite{GRPO}.

\subsection{Overall Performance (RQ1)}
\begin{table*}[ht]
  \centering
  
  \small
  \setlength{\tabcolsep}{3pt}
  % \resizebox{\textwidth}{!}
  {%
    \begin{tabular}{@{}ll*{16}{r}@{}}
      \toprule
      & & \multicolumn{6}{c}{Baselines}
      & \multicolumn{8}{c}{BR-SGBC Variants}
      & \\
      \cmidrule(lr){3-8}
      \cmidrule(lr){9-17}
      Dataset & Budget
        & USCB 
        & BCQ
        & DT
        & GRAD
        & GAVE
        & JD-BP
        & \shortstack{MLP+\\PPO}
        & \shortstack{MLP+\\GRPO}
        & \shortstack{TF+\\PPO}
        & \shortstack{TF+\\GRPO}
        & \shortstack{Bid\\only}
        & \shortstack{Sepa\\rated}
        & \shortstack{ALT-1}
        & \shortstack{Joint\\-RL}
        & \shortstack{No\\-Warm}
        & \shortstack{Improve\\ment} \\
      \midrule

       \shortstack[l]{Auction-\\Net}
        & 50\%  & 86  & 190 & 191 & 204 & 201 & \underline{213}
        & \textbf{243} & 213 & 193 & 176 
        & 189 & 210 & 236 &223 & 197 & \textbf{14.08\%} \\
        & 75\%  & 135 & 259  & 265 & 293 & 296 & \underline{321}
        & \textbf{343} & 292 & 282 & 246
        & 260 & 290 & 337 &317 & 281 & \textbf{6.85\%} \\
        & 100\% & 157 & 321 & 329 & 372 & 376 & \underline{398}
        & \textbf{424} & 369 & 352 & 302
        & 328 & 361 & 420 &398 & 359 & \textbf{6.53\%} \\
        & 125\% & 220 & 379 & 396 & 432 & 421 & \underline{451}
        & \textbf{505} & 434 & 422 & 349
        & 370 & 418 & 497 &470 & 424 & \textbf{11.97\%} \\
        & 150\% & 281 & 429 & 450 & 476 & 467 & \underline{478}
        & \textbf{575} & 504 & 481 & 387
        & 424 & 474 & 561 &535 & 483 & \textbf{20.29\%} \\

      \addlinespace

      \shortstack[l]{Auction\\Net-Sparse}
        & 50\%  & 11.5 & 17.7 & 14.8 & 20.0 & 19.6 & \underline{21.2}
        & \textbf{24.2} & 20.1 & 18.8 & 15.6 & 17.3  & 21.1 & 20.7 & 20.1 & 17.4 & \textbf{14.15\%} \\
        & 75\%  & 14.9 & 24.6 & 22.9 & 28.5 & 28.3 & \underline{32.9}
        & \textbf{33.5} & 29.4 & 25.2 & 21.4 & 25.8 & 29.1 & 29.7 & 29.4 & 24.3 & \textbf{1.82\%} \\
        & 100\% & 17.5 & 31.1  & 29.6 & 37.4 & 37.2 & \underline{\textbf{42.5}}
        & 40.1 & 36.0 & 31.0 & 26.8 & 32.0  &  37.2 & 39.3 & 36.0 & 29.4 & \textbf{-5.65\%} \\
        & 125\% & 26.7 & 34.2 & 34.3 & 43.2 & 42.7 & \underline{44.9}
        & \textbf{47.0} & 40.8 & 38.1 & 30.7 & 37.3  & 44.9  & 46.7 & 40.8 & 36.6 & \textbf{4.68\%} \\
        & 150\% & 31.3 & 37.9 & 44.5 & \underline{47.5} & 47.4 & \underline{47.5}
        & \textbf{52.3} & 46.2 & 40.4 & 36.4 & 42.3  & 51.0 & 52.1 & 46.2 & 42.3 & \textbf{10.11\%} \\

      \bottomrule
    \end{tabular}%
  }
  \caption{Score on AuctionNet and AuctionNet-Sparse
  under different settings. Underlining denotes the strongest baseline. Improvement is calculated as the relative improvement of the best-performing BR-SGBC variant over the strongest baseline. All reported results are averaged over three runs and TF represents the Transformer backbone.}
  \label{tab:offline_result}
\end{table*}

Table~\ref{tab:offline_result} reports the results on AuctionNet-Standard and AuctionNet-Sparse under five budget levels. The evaluation score follows the design of AuctionNet \cite{AuctionNet}, which jointly considers advertiser-side constraint satisfaction and the social welfare:
\begin{equation}
\mathrm{Score}
=
\min\left\{
\left(
\frac{\mathrm{TargetCPA}}{\mathrm{RealizedCPA}}
\right)^2,
1
\right\}
\sum_i conv_i.
\label{eq:evaluation-score}
\end{equation}
Eq.~\ref{eq:evaluation-score} is the official AuctionNet evaluation score and is distinct from the dynamic liquid welfare defined in Eq.~\ref{eq:main-liquid-welfare}, we use it just for benchmark comparison. Among the four backbone--optimizer configurations of BR-SGBC, MLP+PPO consistently achieves the highest score across all datasets and budget levels, demonstrating the effectiveness of combining the MLP policy backbone with PPO.  Overall, BR-SGBC with MLP+PPO outperforms the strongest baseline in nine out of ten dataset--budget configurations. These results demonstrate that BR-SGBC provides robust performance across different budget levels and traffic-density conditions. Unless otherwise specified, all offline ablation studies use an MLP backbone optimized with PPO.

To evaluate BR-SGBC under production conditions, we conduct a seven-day online A/B test against production implementation based on JD-BP~\cite{meng2026jdbp} on a large e-commerce platform. We instantiate BR-SGBC with a Decision Transformer (DT) variant as the policy backbone and PPO as the optimization algorithm. We use DT instead of MLP because the production dataset is substantially larger than the offline benchmark, covering thousands of advertisers and more than one billion impression opportunities. At this scale, DT better captures long-term dependencies in delivery trajectories and empirically outperforms MLP. Both the bidding and charge-correction policies are trained in an RL environment constructed from historical delivery trajectories. During online evaluation, 30\% of traffic is assigned to BR-SGBC, with the remaining eligible traffic serving as the JD-BP control. Assignment is randomized at the campaign-ID-bucket level. BR-SGBC achieves a 1.52\% lift in platform revenue (p=0.01, CI=[0.34\%, 2.70\%]) and a 1.02\% lift in social welfare (p=0.01, CI=[0.33\%, 1.71\%]). while improving the constraint satisfaction rate (CSR) by 0.52pp. Following the A/B test, BR-SGBC was fully deployed on production traffic.

\subsection{Correction mechanism (RQ2)}
To answer RQ2, we isolate the effect of post-auction charge correction by comparing the learned correction policy with a zero-correction counterpart under matched bidding and evaluation settings. We first examine how the welfare benefit develops over the delivery horizon, and then vary the per-step correction bound $\delta_c$ to characterize the trade-off among dynamic liquid welfare, CPA satisfaction, and correction usage.
\begin{figure}[t]
    \centering
    \includegraphics[width=\columnwidth]
    {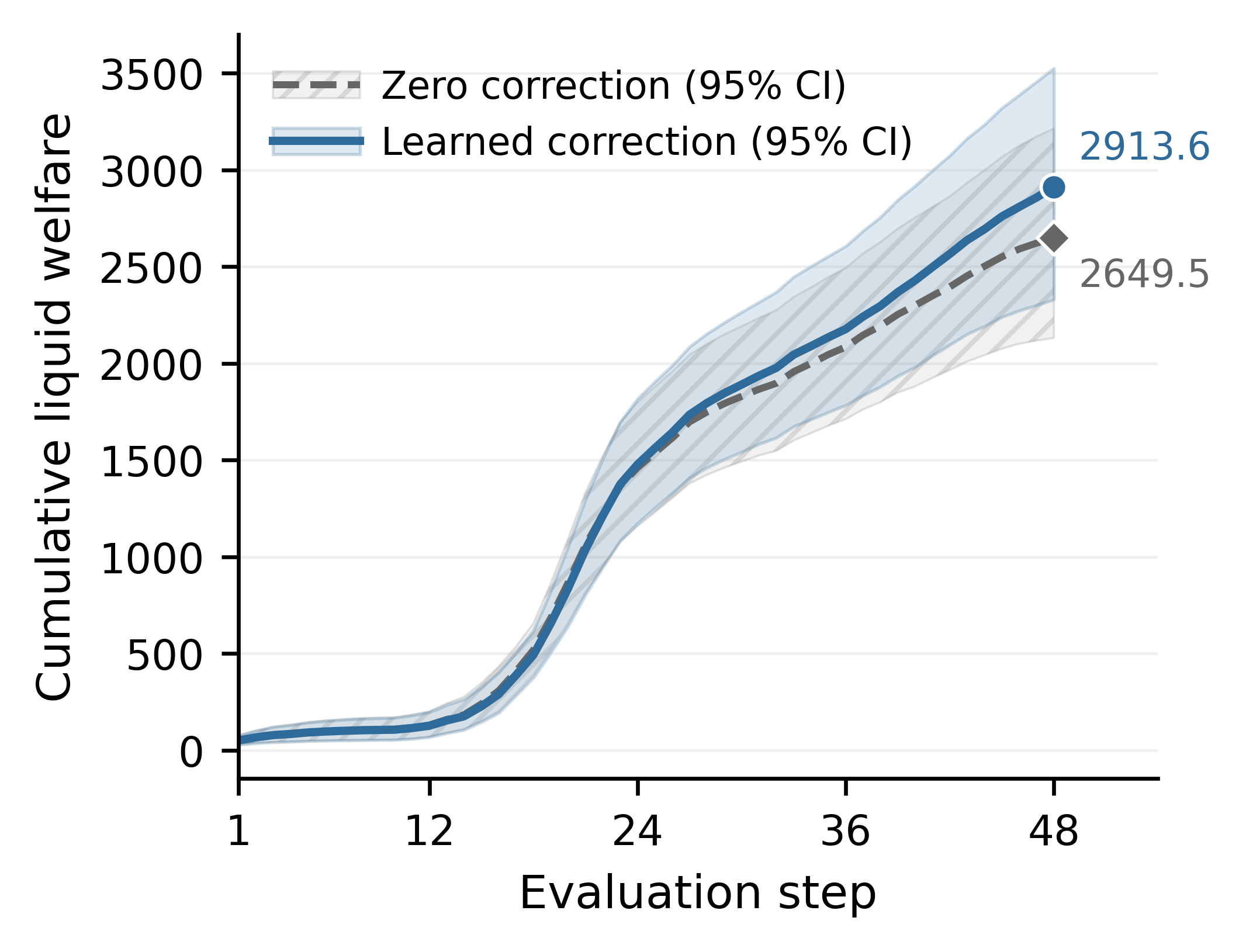}
    \caption{
    Step-wise cumulative dynamic liquid welfare under zero and learned charge correction (\(\delta_c=0.6\)). Bands denote advertiser-clustered 95\% confidence intervals. 
    }
    \label{fig:rq2-step-welfare}
\end{figure}

At each step \(t\), each curve reports the mean cumulative dynamic liquid welfare computed as:
\begin{equation}
W_t(x)
=
\frac{1}{|A|}\sum_a\min\left\{B^a,\sum^t
x_{a,t}\,\mathrm{ctr}_{a,t}\,v_{a,t}\right\}.
\label{eq:RQ2-liquid-welfare}
\end{equation} 

As shown in Fig.~\ref{fig:rq2-step-welfare}, the welfare trajectories are similar in the early stages of delivery but diverge progressively in the latter half of the episode. At the terminal step, learned correction achieves a mean cumulative dynamic liquid welfare of 2913.6, compared with 2649.5 under zero correction, corresponding to an absolute gain of 264.1 and a relative improvement of 9.97\%.

Moreover, we vary the per-step correction bound $\delta_c$ defined in Eq.~\eqref{eq:main-multiplicative-correction}, while holding all other feasibility constraints fixed. Notably correction policy is trained under each value of $\delta_c$. Table~\ref{tab:rq2_delta_c_sensitivity} shows that increasing $\delta_c$ generally improves welfare and CPA satisfaction, while increasing correction usage, measured as the total absolute correction relative to the total base cost, $\mathrm{Correction \quad usage}=\frac{\sum_{a,t}|r_{a,t}|}{\sum_{a,t}p_{a,t}}\times100\%$. The best dynamic liquid welfare is achieved at $\delta_c=0.6$, whereas $\delta_c=0.9$ yields the highest CPA satisfaction.

% Table~\ref{tab:rq2_delta_c_sensitivity} shows that increasing $\delta_c$ generally improves welfare and CPA satisfaction, but requires more frequent correction. The best dynamic liquid welfare is achieved at $\delta_c=0.6$, whereas $\delta_c=0.9$ yields the highest CPA satisfaction. 

% Table~\ref{tab:rq2_delta_c_sensitivity} shows that increasing $\delta_c$ from 0.1 to 0.6 raises dynamic liquid welfare and CPA satisfaction, while correction usage increases from 1.01\% to 26.20\%. Further increasing $\delta_c$ to 0.9 yields the highest CPA satisfaction (91.41\%), but reduces welfare to 2821.3 ($-3.2\%$ relative to $\delta_c=0.6$). These results indicate that greater correction capacity improves constraint satisfaction, but its welfare benefit is not monotonic; among the tested values, $\delta_c=0.6$ achieves the best welfare--correction trade-off.

\subsection{Stackelberg modeling and solver design (RQ3)}

As shown in Table~\ref{tab:offline_result}, under the same MLP backbone, PPO optimizer, and training budget, BR-SGBC achieves higher mean scores than Bid-Only, Separated, Joint-RL, and Alt-1 in all ten dataset--budget configurations. The comparison with Bid-Only demonstrates the benefit of an explicit correction interface, while the comparisons with Separated, Joint-RL, and Alt-1 highlight the value of modeling and optimizing the follower response rather than using independent, flat joint, or one-step alternating optimization. These results provide empirical evidence for the robustness of BR-SGBC across budget levels and traffic-density conditions. Removing supervised leader warm-starting also reduces the score in every configuration. This result is consistent with the intended role of warm-starting: providing a behaviorally meaningful initial traffic distribution before follower-response learning begins. Together, these comparisons show that BR-SGBC benefits from both its response-aware Stackelberg optimization structure and its supervised leader initialization across budget levels and traffic-density conditions. 

\begin{table}[t]
    \centering
    \small
    \setlength{\tabcolsep}{4.5pt}
    \begin{tabular}{c c c c c c}
        \toprule
        $\delta_c$
        & \shortstack{Correction\\usage }
        & \shortstack{Dynamic liquid\\welfare }
        & \shortstack{CPA\\satisfaction } \\
        \midrule
        0.1          & 1.01\%  & 2418.9          & 64.84\%          \\
        0.3          & 13.44\% & 2479.3         & 76.56\%          \\
        0.6         & 26.20\% & \textbf{2913.6}   & 89.84\%          \\
        0.9  & 30.24\% & 2821.3   & \textbf{91.41\%} \\
        \bottomrule
    \end{tabular}
    \caption{Sensitivity analysis of the correction region $\delta_c$}
    \label{tab:rq2_delta_c_sensitivity}
\end{table}

%% file: sections/conclusion.tex
This paper presented a framework for joint bidding--charge correction optimization in auto-bidding systems. The dynamic welfare analysis identifies the value of charge correction. SGBC formulates their asymmetric interaction as a Stackelberg game, while BR-SGBC approximates its solution through empirical best-response training and trust-region leader updates. Online and offline experiments demonstrate its effectiveness. Future work could more precisely model how bidding and charging jointly affect advertiser feedback.

% \noindent\textbf{Limitations.} Current formulation focuses on tCPA constraints; extending to multiple simultaneous constraints remains open. Two-stage alternating optimization requires more training time than end-to-end approaches. New advertisers without historical data may experience suboptimal performance during initial exploration.

% \noindent\textbf{Future Work.} We identify several promising directions: (1) multi-constraint optimization through constrained multi-objective methods; (2) multi-agent extensions modeling interactions between competing advertisers; (3) online adaptation mechanisms for rapid response to market changes; (4) joint optimization of auction rules alongside bidding-charge correction strategies.

%% file: sections/appendix.tex
This appendix collects the material referenced throughout the main text.
Sections A--B give the complete trajectory-level welfare model and the
conditional proof of Theorem~\ref{thm:entangled}.  Section C states the updated
SGBC objectives and gives the corresponding equilibrium results.  Section D
documents model configuration, training, infrastructure, and the online A/B
protocol.  All structural conditions used by the welfare proof are stated
explicitly.

\section{A. Complete Dynamic-Welfare Model}
\label{supp:model}

This section fixes the decision order, units, feasible correction policies, and comparison benchmark used by the welfare analysis.  The guarantee is pathwise: for a randomized bidding--correction policy, all statements apply after conditioning on its realized internal randomness.

\subsection{Auto-bidding with Charge Correction}

First, we consider an auto-bidding scenario without charge correction.  Advertiser $a$ participating in $T$ sequential auctions.  Let $v_{a,t}$ be its per-click value at opportunity $t$, $x_{a,t}\in\{0,1\}$ the allocation indicator, and $\mathrm{ctr}_{a,t}\in[0,1]$ the click-through rate.  In the absence of post-auction correction, the advertiser's delivery objective is
\begin{equation}
\begin{aligned}
\max_{x}\quad&\sum_{t=1}^T x_{a,t}\,\mathrm{ctr}_{a,t}\,v_{a,t}\\
\text{s.t.}\quad
&\sum_{t=1}^T x_{a,t}\,\mathrm{ctr}_{a,t}\,p_{a,t}\le B^a,\\
&\frac{\sum_{t=1}^T x_{a,t}\,\mathrm{ctr}_{a,t}\,p_{a,t}}
      {\sum_{t=1}^T x_{a,t}\,\mathrm{ctr}_{a,t}\,\mathrm{cvr}_{a,t}}
\le\tau^a,
\end{aligned}
\label{eq:supp-advertiser-obj}
\end{equation}
where $p_{a,t}$ is the per-click base charge, $B^a$ is the budget, $\mathrm{cvr}_{a,t}$ is the conversion rate, and $\tau^a$ is the target CPA.

when post-auction charge correction is available, the effective per-click charge becomes $\widetilde p_{a,t}=p_{a,t}-r_{a,t}$.  The corrected delivery objective is
\begin{equation}
\begin{aligned}
\max_{x,\,r}\quad&\sum_{t=1}^T x_{a,t}\,\mathrm{ctr}_{a,t}\,v_{a,t}\\
\text{s.t.}\quad
&\sum_{t=1}^T x_{a,t}\,\mathrm{ctr}_{a,t}\,\widetilde p_{a,t}\le B^a,\\
&\frac{\sum_{t=1}^T x_{a,t}\,\mathrm{ctr}_{a,t}\,\widetilde p_{a,t}}
      {\sum_{t=1}^T x_{a,t}\,\mathrm{ctr}_{a,t}\,\mathrm{cvr}_{a,t}}
\le\tau^a,\\
&r_t\in\mathcal R_t(\Delta),\quad
\sum_{t=1}^T\lVert r_t\rVert\le R_T.
\end{aligned}
\label{eq:supp-advertiser-obj-corrected}
\end{equation}
The additional constraints restrict each correction to the per-step feasible set $\mathcal R_t(\Delta)$ and impose a cumulative correction budget $R_T$.  Correction expands the feasible charge space while leaving the allocation mechanism unchanged; the welfare analysis in Section~B quantifies this expansion's efficiency.

To solve Eq.~\eqref{eq:supp-advertiser-obj-corrected} online, we apply the Lagrangian dual approach.  Assign dual variable $\alpha_{a,c,t}\ge0$ to each constraint $c$ of advertiser $a$ at time $t$, and let $\Lambda_{a,t}=\lambda_0+\sum_c\alpha_{a,c,t}$ with a fixed $\lambda_0>0$.  The welfare-compatible primal--dual policy predicts the later correction by $\widehat r_{a,t}$ before the auction and submits the bid
\begin{equation}
b_{a,t}
=\frac{v_{a,t}+\sum_c\alpha_{a,c,t}v_{a,c,t}
      +\Lambda_{a,t}\widehat r_{a,t}}
     {\Lambda_{a,t}}.
\label{eq:supp-bid-formula}
\end{equation}

To update the dual variables online, decompose each cumulative constraint into per-step increments.  For constraint $c$, define the raw constraint drift before correction as
\begin{equation}
d_{a,c,t}
=x_{a,t}\mathrm{ctr}_{a,t}(p_{a,t}-v_{a,c,t})
-\frac{B_c^a}{T},
\label{eq:supp-raw-drift}
\end{equation}
where $B_c^a$ is the horizon allowance and $v_{a,c,t}$ is the constraint-specific per-click value ($v_{a,c,t}=0,\,B_c^a=B^a$ for budget; $v_{a,c,t}=\tau^a\mathrm{cvr}_{a,t},\,B_c^a=0$ for target-CPA).  Let $r_t=(r_{a,t})_a$ be the correction vector and $M_t$ the linear map converting corrections to constraint coordinates (for one advertiser and one constraint, $M_t r_t=x_t\mathrm{ctr}_t r_t$).  The \emph{residual increment} after correction is
\begin{equation}
g_t:=d_t-M_t r_t,
\label{eq:supp-residual-increment}
\end{equation}
and the dual variables are updated by
\begin{equation}
\alpha_{a,c,t+1}
=\Pi_{[0,\bar\alpha]}
\bigl[\alpha_{a,c,t}+\eta\, g_{a,c,t}\bigr].
\label{eq:supp-dual-update}
\end{equation}
The correction at each step must be $\mathcal H_t$-measurable, lie in $r_t\in\mathcal R_t(\Delta)$, and satisfy the cumulative budget $U_T(r):=\sum_{t=1}^T\lVert r_t\rVert\le R_T$.

The realized residual mismatch and the per-step and cumulative weighted prediction mismatches are
\begin{align}
\widehat D_T(r;\omega)
&:=\sum_{t=1}^T\lVert g_t\rVert,
\label{eq:supp-realized-residual}\\
\varepsilon_t^{\mathrm{pred}}
&:=\sum_a x_{a,t}\Lambda_{a,t}\mathrm{ctr}_{a,t}
\lvert r_{a,t}-\widehat r_{a,t}\rvert,\\
E_T^{\mathrm{pred}}
&:=\sum_{t=1}^T\varepsilon_t^{\mathrm{pred}}.
\label{eq:supp-prediction-error}
\end{align}

\subsection{Trajectory Welfare, Benchmark, and Ratio}

Define advertiser $a$'s raw trajectory value and the dynamic liquid welfare by
\begin{align}
V_a(x)&:=\sum_{t=1}^T
x_{a,t}\mathrm{ctr}_{a,t}v_{a,t},\\
W_T(x)&:=\sum_a\min\{B^a,V_a(x)\}.
\label{eq:supp-liquid-welfare}
\end{align}
For an online policy $\pi$, let $\mathrm{ALG}_T^\Delta(\pi,\omega;R_T)=W_T(x^\pi(\omega))$.  The full-hindsight benchmark observes $\omega_{1:T}$ but receives no additional correction resources:
\begin{equation}
\mathrm{OPT}_T^\Delta(\omega;R_T)
:=\max_{(x,r)\in\mathcal F^\Delta(\omega;R_T)}W_T(x),
\label{eq:supp-opt}
\end{equation}
where $\mathcal F^\Delta$ imposes the same cumulative constraints, per-step correction capacity, total correction budget, charge bounds, and auction-side feasibility conditions as the online policy.  For $\Omega_T^+:=\{\omega:\mathrm{OPT}_T^\Delta(\omega;R_T)>0\}$, define
\begin{align}
\rho_T(\pi,\omega;\Delta,R_T)
&:=\frac{\mathrm{ALG}_T^\Delta(\pi,\omega;R_T)}
        {\mathrm{OPT}_T^\Delta(\omega;R_T)},\\
\mathrm{DWR}_T(\pi;\Delta,R_T)
&:=\inf_{\omega\in\Omega_T^+}
\rho_T(\pi,\omega;\Delta,R_T).
\label{eq:supp-dwr}
\end{align}

\section{B. Conditional Dynamic-Welfare Proof}
\label{supp:welfare-proof}

The proof first makes capped welfare additive, then uses an explicit critical-price condition together with the projected-dual potential to control missed welfare over the trajectory.  This separates the primitive auction condition from the sequence-level bound proved below.

\subsection{Proof Conditions}

The controller, correction, and cumulative billing conditions are collected in one trajectory-level regularity assumption.  The mechanism-specific critical-price condition is introduced only when the charging argument needs it.

\begin{assumption}[Trajectory feasibility and controller regularity]
\label{ass:supp-feasibility}
Values, charges, CTRs, corrections, dual variables, and operator norms of $M_t$ are uniformly bounded in consistent per-impression expected units; in particular, $\lVert g_t\rVert\le G<\infty$ and $\Lambda_{a,t}\ge\lambda_0>0$.  The online policy and hindsight benchmark obey the same cumulative constraints, correction sets, usage cap, and payment bounds, while the deployment action filter makes the online trajectory feasible and ensures $\widetilde p_{a,t}\ge0$.  At the analyzed horizon, every advertiser's cumulative corrected payment
\begin{equation}
P_{a,T}^{\mathrm{corr}}
:=\sum_{t=1}^T x_{a,t}\mathrm{ctr}_{a,t}\widetilde p_{a,t}
\le V_a(x^\pi).
\label{eq:supp-payment-value}
\end{equation}
The correction norm is chosen with a fixed $C_R<\infty$ such that
\begin{equation}
\sum_a x_{a,t}\mathrm{ctr}_{a,t}|r_{a,t}|
\le C_R\lVert r_t\rVert
\quad\text{for every feasible }(x_t,r_t).
\label{eq:supp-correction-norm}
\end{equation}
Finally, the projected update has no positive upper clipping,
\begin{equation}
\alpha_{c,t+1}\ge\alpha_{c,t}+\eta g_{c,t}.
\label{eq:supp-no-clipping}
\end{equation}
For fixed $\alpha_t$ and $\widehat r_t$, the allocation rule ranks exactly the score implemented by Eq.~\eqref{eq:supp-bid-formula}, using a fixed measurable tie-breaking rule.
\end{assumption}

\subsection{Capped Attribution and Overlap}

For an offline-optimal allocation $x^*$, define $z^*_{a,t}=x^*_{a,t}\mathrm{ctr}_{a,t}v_{a,t}$.

\begin{lemma}[Capped-welfare decomposition]
\label{lem:supp-attribution}
For every advertiser $a$, there are weights $q^*_{a,t}\in[0,z^*_{a,t}]$ such that
\begin{equation}
\sum_tq^*_{a,t}=\min\{B^a,\sum_tz^*_{a,t}\}.
\label{eq:supp-attribution}
\end{equation}
If $O(a)$ is the set of impressions attributed to $a$ offline and $A(a)$ the set won by $a$ online, then
\begin{align}
\mathrm{Overlap}_T
&:=\sum_a\sum_{t\in O(a)\cap A(a)}q^*_{a,t},\\
\mathrm{NonOverlap}_T
&:=\sum_a\sum_{t\in O(a)\setminus A(a)}q^*_{a,t},
\end{align}
and
\begin{equation}
\mathrm{OPT}_T=\mathrm{Overlap}_T+\mathrm{NonOverlap}_T.
\label{eq:supp-welfare-decomposition}
\end{equation}
Moreover, $\mathrm{Overlap}_T\le\mathrm{ALG}_T$.
\end{lemma}

\begin{proof}
Truncate the nonnegative sequence $(z^*_{a,t})_t$ in any fixed order when its running total reaches $B^a$.  The retained amounts define $q^*_{a,t}$ and sum to advertiser $a$'s capped offline welfare.  Partitioning the retained terms according to whether the same advertiser wins online gives Eq.~\eqref{eq:supp-welfare-decomposition}.  For each advertiser, its overlap attribution is at most both $B^a$ and the raw value it wins online, and hence at most its online liquid welfare.  Summing proves the final claim.
\end{proof}

\subsection{Primal--Dual Controller Facts}

Under Assumption~\ref{ass:supp-feasibility}, the bid in Eq.~\eqref{eq:supp-bid-formula} maximizes the single-step Lagrangian
\begin{equation}
\begin{aligned}
L_t(x)=\sum_a x_{a,t}\mathrm{ctr}_{a,t}\Bigl[
&v_{a,t}+\sum_c\alpha_{a,c,t}v_{a,c,t}\\
&+\Lambda_{a,t}\widehat r_{a,t}-\Lambda_{a,t}p_{a,t}
\Bigr]
\end{aligned}
\label{eq:supp-lagrangian}
\end{equation}
over feasible single-impression allocations.

For any fixed comparator $\alpha\in[0,\bar\alpha]^{|C|}$, define the projected-dual state potential
\begin{equation}
\Phi_t(\alpha)
:=\frac{\lVert\alpha_t-\alpha\rVert^2}{2\eta}.
\label{eq:supp-dual-potential}
\end{equation}
Non-expansiveness of projection gives the one-step amortization
\begin{equation}
\langle\alpha-\alpha_t,g_t\rangle
\le
\Phi_t(\alpha)-\Phi_{t+1}(\alpha)
+\frac{\eta}{2}\lVert g_t\rVert^2.
\label{eq:supp-potential-step}
\end{equation}
Summing this inequality yields
\begin{equation}
\sum_{t=1}^T\langle\alpha-\alpha_t,g_t\rangle
\le
\frac{\lVert\alpha_1-\alpha\rVert^2}{2\eta}
+\frac{\eta}{2}\sum_{t=1}^T\lVert g_t\rVert^2
=O(\sqrt T)
\label{eq:supp-regret}
\end{equation}
for $\eta=\Theta(T^{-1/2})$.  The dual variable $\alpha_{a,c,t}$ acts as the pacing multiplier that modulates bid aggressiveness.  This bound states that the cumulative cost of learning the right pacing---compared with the hindsight-optimal fixed multiplier---is at most $O(\sqrt T)$.  In practice it requires (i)~a step size calibrated to the delivery horizon and (ii)~explicit system bounds on per-impression charges and values.

Equation~\eqref{eq:supp-no-clipping} also implies, coordinatewise,
\begin{equation}
\left[\sum_{t=1}^T g_{c,t}\right]_+
\le\frac{\bar\alpha}{\eta}=O(\sqrt T).
\label{eq:supp-violation}
\end{equation}
Here $[\sum_t g_{c,t}]_+$ is the total amount by which the budget or CPA constraint is violated after correction.  The bound guarantees that even without a hard enforcement filter, cumulative overspend or CPA overshoot is at most $O(\sqrt T)$---negligible relative to the $O(T)$ budget in long delivery horizons.  The key practical requirement is that the pacing multiplier upper bound $\bar\alpha$ is set large enough so that the controller can always suppress bids sufficiently when constraints are tight; if an engineering cap restricts $\bar\alpha$ too aggressively, the no-clipping condition fails and overshoot may grow linearly.

\paragraph{Proof sketch.}
The Lagrangian-oracle fact follows by dividing the score in Eq.~\eqref{eq:supp-lagrangian} by $\Lambda_{a,t}>0$.  The regret bound follows by expanding $\lVert\alpha_t+\eta g_t-\alpha\rVert^2$ and telescoping.  The violation bound follows by summing $\eta g_{c,t}\le\alpha_{c,t+1}-\alpha_{c,t}$.  If the hard action filter is omitted, Eq.~\eqref{eq:supp-violation} is the corresponding bicriteria constraint guarantee.

\subsection{Amortized Critical-Price Charging}
\label{supp:charging}

Define per-step and cumulative base and corrected payments in per-impression expected units:
\begin{align}
\pi_t^{\mathrm{base}}
&:=\sum_a x_{a,t}\mathrm{ctr}_{a,t}p_{a,t},&
P_T^{\mathrm{base}}
&:=\sum_{t=1}^T\pi_t^{\mathrm{base}},\\
\pi_t^{\mathrm{corr}}
&:=\sum_a x_{a,t}\mathrm{ctr}_{a,t}\widetilde p_{a,t},&
P_T^{\mathrm{corr}}
&:=\sum_{t=1}^T\pi_t^{\mathrm{corr}}.
\end{align}
Let
\begin{equation}
\begin{aligned}
m_t
&:=\sum_{a:\,t\in O(a)\setminus A(a)}q^*_{a,t},\\
\mathrm{NonOverlap}_T
&=\sum_{t=1}^T m_t.
\end{aligned}
\label{eq:supp-missed-value}
\end{equation}

\begin{assumption}[Amortized critical-price compatibility]
\label{ass:supp-pointwise-charge}
For the concrete single-slot auction, the base charge is the critical payment for the Lagrangian score implemented by Eq.~\eqref{eq:supp-bid-formula}.  Its threshold rule and resource-state accounting admit a fixed dual certificate $\alpha^\star\in[0,\bar\alpha]^{|C|}$ and constants $c_D,c_P\ge0$ such that, at every opportunity,
\begin{equation}
m_t
\le
\pi_t^{\mathrm{base}}
+\langle\alpha^\star-\alpha_t,g_t\rangle
+c_D\lVert g_t\rVert
+c_P\varepsilon_t^{\mathrm{pred}}.
\label{eq:supp-amortized-charge}
\end{equation}
The certificate is fixed over the trajectory rather than selected after observing its terminal errors.  Equation~\eqref{eq:supp-amortized-charge} must be verified from the concrete rank score, critical-price identity, tie-breaking rule, and budget/CPA state transition.
\end{assumption}

Assumption~\ref{ass:supp-pointwise-charge} is the precise mechanism-level bridge hidden by a generic charging condition, but it is local rather than a restatement of the desired sequence bound.  The dual-state term is amortized by Eq.~\eqref{eq:supp-potential-step}; the remaining two terms are the realized residual and correction-prediction mismatch already defined by the model.  Truthfulness alone does not imply this condition.  A multi-slot extension introduces the corresponding critical-payment multiplicity.

\begin{lemma}[Dynamic non-overlap charging]
\label{lem:supp-nonoverlap}
Under Assumptions~\ref{ass:supp-feasibility} and~\ref{ass:supp-pointwise-charge},
\begin{equation}
\begin{aligned}
\mathrm{NonOverlap}_T\le{}&
\mathrm{ALG}_T+C_RU_T(r)+C_0\sqrt T\\
&+C_D\widehat D_T+C_PE_T^{\mathrm{pred}}.
\end{aligned}
\label{eq:supp-nonoverlap}
\end{equation}
\end{lemma}

\begin{proof}
Sum Eq.~\eqref{eq:supp-amortized-charge} and apply Eq.~\eqref{eq:supp-regret} with $\alpha=\alpha^\star$.  The dual-potential terms telescope, while $\sum_t\lVert g_t\rVert=\widehat D_T$ and $\sum_t\varepsilon_t^{\mathrm{pred}}=E_T^{\mathrm{pred}}$.  After absorbing fixed coefficients,
\begin{equation}
\mathrm{NonOverlap}_T
\le
P_T^{\mathrm{base}}+C_0\sqrt T
+C_D\widehat D_T+C_PE_T^{\mathrm{pred}}.
\label{eq:supp-base-nonoverlap}
\end{equation}
Next, $p_{a,t}=\widetilde p_{a,t}+r_{a,t}$ and Eq.~\eqref{eq:supp-correction-norm} give
\begin{equation}
P_T^{\mathrm{base}}
\le P_T^{\mathrm{corr}}+C_RU_T(r).
\label{eq:supp-base-corrected}
\end{equation}
Exact budget feasibility and Eq.~\eqref{eq:supp-payment-value} imply, for every advertiser, $P_{a,T}^{\mathrm{corr}}\le\min\{B^a,V_a(x^\pi)\}$.  Hence
\begin{equation}
P_T^{\mathrm{corr}}
\le\sum_a\min\{B^a,V_a(x^\pi)\}
=\mathrm{ALG}_T.
\label{eq:supp-payment-welfare}
\end{equation}
Substituting Eqs.~\eqref{eq:supp-base-corrected} and \eqref{eq:supp-payment-welfare} into Eq.~\eqref{eq:supp-base-nonoverlap} proves the claim.
\end{proof}

\subsection{Finite-Horizon Guarantee and Main-Paper Corollaries}

\begin{theorem}[Conditional finite-horizon welfare guarantee]
\label{thm:supp-finite}
Under Assumptions~\ref{ass:supp-feasibility} and~\ref{ass:supp-pointwise-charge}, the realized welfare-compatible trajectory satisfies
\begin{equation}
\begin{aligned}
\mathrm{ALG}_T^\Delta
\ge{}&\frac12\mathrm{OPT}_T^\Delta
-\frac{C_R}{2}U_T(r)-\frac{C_0}{2}\sqrt T\\
&-\frac{C_D}{2}\widehat D_T
-\frac{C_P}{2}E_T^{\mathrm{pred}}.
\end{aligned}
\label{eq:supp-finite-bound}
\end{equation}
Consequently, $U_T(r)\le R_T$ and a relabeling of positive constants give Theorem~\ref{thm:entangled} in the main paper.
\end{theorem}

\begin{proof}
Lemma~\ref{lem:supp-attribution} gives the exact decomposition and $\mathrm{Overlap}_T\le\mathrm{ALG}_T$.  Combining it with Lemma~\ref{lem:supp-nonoverlap} gives
\begin{equation}
\begin{aligned}
\mathrm{OPT}_T\le{}&
2\mathrm{ALG}_T+C_RU_T(r)+C_0\sqrt T\\
&+C_D\widehat D_T+C_PE_T^{\mathrm{pred}}.
\end{aligned}
\end{equation}
Rearranging proves Eq.~\eqref{eq:supp-finite-bound}.
\end{proof}

\paragraph{Proof of Corollary~\ref{cor:dynamic-static-gap}.}
For the feasible zero-correction policy, set $r_t=\widehat r_t=0$.  Then $U_T=E_T^{\mathrm{pred}}=0$ and the residual is $\widehat D_T^0(\omega)$.  Divide Eq.~\eqref{eq:supp-finite-bound} by the positive common benchmark $\mathrm{OPT}_T^\Delta(\omega;R_T)$ and absorb the factor $1/2$ into the constants.  This gives the lower bound in the main paper; subtracting it from $1/2$ gives its displayed finite-horizon gap.  A uniform normalized error bound permits taking the infimum over $\Omega_T^+$.

\paragraph{Proof of Corollary~\ref{cor:correction-improvement}.}
Apply Theorem~\ref{thm:supp-finite} to the corrected policy and use the same benchmark as for the zero-correction policy.  Subtracting the two lower bounds cancels the common $1/2$ and $C_0\sqrt T$ terms.  The corrected bound is strictly higher whenever the reduction in residual penalty exceeds the actual usage and prediction penalties.  Replacing actual usage by $R_T$ gives the sufficient condition stated in the main paper.  A strict worst-case DWR ordering additionally requires the normalized improvement to have a positive infimum over $\Omega_T^+$.

% \paragraph{Scope of the welfare result.}
% Theorem~\ref{thm:supp-finite} analyzes the welfare-compatible primal--dual
% policy in Section A.  Its residual term motivates the
% correction objective used by SGBC, but it is not an unconditional welfare
% guarantee for an arbitrary neural bidding policy returned by BR-SGBC.

\section{C. SGBC Equilibrium Theory}
\label{supp:sgbc-theory}

The correction attainable on a trajectory depends on the allocation and base charges induced by bidding.  Conversely, the bidding module should anticipate the correction response.  Their decision times and information sets therefore define a conditional leader--follower problem within one auto-bidding system.

At time $t$, the bidding leader samples $a_t^b\sim\pi^b(\cdot\mid s_t)$.  After the auction produces observation $o_t$, including the realized allocation and base charge, the correction follower samples $a_t^c\sim\pi^c(\cdot\mid s_t,a_t^b,o_t)$.  The action $a_t^c$ induces a feasible correction $r_t\in\mathcal R_t(\Delta)$.  In accordance with the updated formulation in the main paper, define
\begin{equation}
\ell_t^{\mathrm{corr}}
:=\lVert d_t-M_tr_t\rVert+\lambda_r\lVert r_t\rVert,
\qquad \lambda_r\geq0.
\label{eq:supp-correction-loss}
\end{equation}
The leader maximizes trajectory-level liquid welfare, whereas the follower minimizes the residual constraint mismatch together with correction usage:
\begin{align}
J_b(\pi^b,\pi^c)
&:=\mathbb E\!\left[
W_T\bigl(x^{\pi^b,\pi^c}\bigr)\right],\\
J_c(\pi^b,\pi^c)
&:=-\mathbb E\!\left[\sum_{t=1}^T
\ell_t^{\mathrm{corr}}\right].
\label{eq:supp-sgbc-objectives}
\end{align}
The regularizer in Eq.~\eqref{eq:supp-correction-loss} discourages excessive charge adjustment and is the policy-level analogue of the correction-usage term in the welfare bound.  The prediction mismatch $E_T^{\mathrm{pred}}$ is not part of the follower objective because it depends jointly on the pre-auction prediction and the post-auction response, rather than on the follower alone.  The welfare theorem in Section~B continues to apply only to its welfare-compatible primal--dual policy class; the SGBC objectives above do not transfer that guarantee to an arbitrary neural policy.

For a fixed leader,
\begin{align}
\BR(\pi^b)
&:=\arg\max_{\pi^c\in\Pi_c}J_c(\pi^b,\pi^c),\\
\Phi(\pi^b)
&:=\max_{\pi^c\in\BR(\pi^b)}J_b(\pi^b,\pi^c).
\label{eq:supp-leader-value}
\end{align}
An optimistic Stackelberg equilibrium is a pair $(\pi^{b,*},\pi^{c,*})$ satisfying
\begin{align}
\pi^{b,*}&\in\arg\max_{\pi^b\in\Pi_b}\Phi(\pi^b),\\
\pi^{c,*}&\in\arg\max_{\pi^c\in\BR(\pi^{b,*})}
J_b(\pi^{b,*},\pi^c).
\label{eq:supp-optimistic-equilibrium}
\end{align}

\begin{assumption}[Equilibrium regularity]
\label{ass:supp-compact}
The state and action spaces and policy classes $\Pi_b,\Pi_c$ are compact under their stated topologies.  The transition kernel, reward functions, correction operator, and induced returns $J_b,J_c$ are continuous in the policy arguments.
\end{assumption}

\begin{proposition}[Existence of an optimistic equilibrium]
\label{prop:supp-existence}
Under Assumption~\ref{ass:supp-compact}, SGBC has an optimistic Stackelberg equilibrium.
\end{proposition}

\begin{proof}
By the maximum theorem, continuity of $J_c$ and compactness of $\Pi_c$ make $\BR$ nonempty, compact-valued, and upper hemicontinuous.  Continuity of $J_b$ then ensures that the maximum defining $\Phi(\pi^b)$ is attained and that $\Phi$ is upper semicontinuous.  Compactness of $\Pi_b$ gives a maximizer $\pi^{b,*}$; selecting a response in $\BR(\pi^{b,*})$ that maximizes $J_b$ gives Eq.~\eqref{eq:supp-optimistic-equilibrium}.
\end{proof}

\section{D. Implementation and Online Experiment Details}
\label{supp:implementation}

This section reports the full implementation details for both the offline benchmark and the real-world online deployment.  We organize each setting along four axes: model architecture, environment configuration, RL training parameters, and compute infrastructure.

%% ============================================================
\subsection{D.1 Offline Experiment Configuration}
\label{supp:impl-offline}
%% ============================================================

\paragraph{Model architecture.}
In offline experiments, we evaluate two policy backbones: MLP and DT-style causal Transformer.  Combining these backbones with PPO and GRPO gives the four configurations reported in the main experiments: MLP+PPO, MLP+GRPO, DT+PPO, and DT+GRPO.  Under either backbone, the bidding and correction policies have identical architectures but maintain independent parameters without sharing an encoder or backbone.  State features are normalized using the saved training-set statistics,$(s-\mathrm{state\_mean})/\mathrm{state\_std}$. For both backbones, the scalar policy output parameterizes a tanh-transformed Gaussian distribution and is rescaled to the corresponding feasible action interval: $[0,10]$ for bidding and $[-\delta_c,\delta_c]$ for charge correction. Table~\ref{tab:supp-policy-architecture} summarizes the two architectures.

\begin{table}[t]
\centering
\caption{Policy backbones used in the replay-based benchmark.
Parameter counts are reported per policy unless stated otherwise.}
\label{tab:supp-policy-architecture}
\setlength{\tabcolsep}{3pt}
\begin{tabular}{@{}p{0.38\columnwidth}
                    p{0.22\columnwidth}
                    p{0.30\columnwidth}@{}}
\toprule
Parameter & MLP & Transformer \\
\midrule
Input feature dimension & $16$ & $16$ \\
Input & Current state & History state/action \\
Context length & One step & $10$ steps \\
Hidden dimension & $128$ & $64$ \\
Attention heads  & -- & $1$ \\
FFN dimension & -- & $512$ \\
Activation & ReLU & GELU \\
Dropout  & -- & $0.1$ \\
Positional encoding & -- & Learned embedding \\
Output dimension & $1$ & $1$ \\
Action distribution& Tanh-Gaussian & Tanh-Gaussian \\
Trainable parameters per policy& $18{,}818$ & $257{,}939$ \\
\bottomrule
\end{tabular}
\end{table}

\paragraph{Environment configuration.}
We evaluate on AuctionNet, a large-scale public advertising benchmark with approximately 500{,}000 impression opportunities per period.  Two traffic-density settings are used: AuctionNet-Standard and AuctionNet-Sparse (reduced conversion density).  Each setting is tested under five budget levels ($50\%$--$150\%$ of the nominal budget).  The state space consists of 16-dimensional features capturing budget residual, time remaining, impression statistics, and historical performance.  Each episode corresponds to one full delivery period.

We construct an offline-data-driven counterfactual replay simulator from these records.  The simulator retains auction context from the logs, including the predicted conversion probability $p_{t,i}$, its uncertainty $\sigma_{t,i}$, the historical least-winning cost $\ell_{t,i}$, advertiser budgets, CPA constraints, advertiser metadata, and period and timestep identifiers. Logged bids, allocations, payments, exposures, and realized conversions are not reused as RL transitions.

At decision tick $t$, the current bidding policy produces a bidding multiplier $a_t^b$, from which the simulator reconstructs the bid for opportunity $i$ as $b_{t,i}=a_t^b\,\tau\,p_{t,i}$ where $\tau$ is the advertiser's CPA constraint.  An opportunity is eligible for allocation when $b_{t,i}\ge \ell_{t,i}$.  The correction policy subsequently produces $a_t^c\in[-\delta_c,\delta_c]$, resulting in the corrected payment $c_{t,i}=\ell_{t,i}(1+a_t^c)$. Subject to the remaining-budget constraint, the simulator determines the delivered opportunities and samples their counterfactual conversion probabilities and outcomes. It then recomputes cumulative raw and corrected costs, conversions, remaining budget, policy rewards, and the next 16-dimensional state, which captures the remaining budget and time, current impression statistics, and historical delivery performance.  Therefore, although the exogenous auction context originates from offline logs, both bidding and correction policies generate fresh trajectories and are updated on-policy within the reconstructed simulator. The historical least-winning cost is treated as a fixed exogenous market-price trace.  The environment therefore represents a single-advertiser counterfactual response environment rather than a fully multi-agent simulator in which competing advertisers simultaneously change their bids.  We consider AuctionNet-Standard and AuctionNet-Sparse, the latter having reduced conversion density, and evaluate both settings under five budget levels ranging from $50\%$ to $150\%$ of the nominal budget.  Periods 7--23 are used for training, periods 24--25 for validation, and periods 26--27 for held-out testing.

\paragraph{RL training parameters.}
We optimize each policy backbone using either PPO or GRPO.  The bidding policy is first warm-started by behavioral cloning for $10{,}000$ gradient steps with a batch size of $256$.  Alternating RL optimization then runs for $200$ outer rounds.  Each round contains $32$ bidding-policy episodes followed by $32$ correction-policy episodes, resulting in $64$ episodes per round and $12{,}800$ training episodes in total.  When one policy is updated, the counterpart policy is frozen and acts deterministically.

PPO uses an actor--critic architecture, with both networks optimized by Adam using the same learning rate.  GRPO does not use a critic, discount factor, GAE, or value loss.  For GRPO, each policy-update stage contains four groups of eight complete trajectories.  The trajectories within a group use the same advertiser--period and matched exogenous random conditions.  For trajectory $i$ in a group of size $G=8$, its episode-level advantage is
\begin{equation}
A_i =
\frac{R_i-\operatorname{mean}(R_{1:G})}
     {\operatorname{std}(R_{1:G})+10^{-8}}.
\end{equation}
The same advantage is assigned to all decisions in the corresponding trajectory, after which the actor is updated using a PPO-style clipped importance-ratio objective.  Models are validated every five rounds, and the checkpoint with the highest validation score is used for held-out testing.  Table~\ref{tab:supp-optimization-offline} summarizes the complete configuration.

\begin{table*}[t]
\centering
\setlength{\tabcolsep}{1mm}
\begin{tabular}{@{}p{0.15\textwidth}
                    p{0.31\textwidth}
                    p{0.20\textwidth}
                    p{0.20\textwidth}@{}}
\toprule
Group & Parameter & PPO & GRPO \\
\midrule
Optimization
    & Optimizer
    & Adam
    & Adam \\
Optimization
    & Actor learning rate
    & $3\times10^{-4}$
    & $3\times10^{-4}$ \\
Optimization
    & Critic learning rate
    & $3\times10^{-4}$
    & Not used \\
Optimization
    & Minibatch size
    & $64$ decisions
    & $64$ decisions \\
Optimization
    & Update epochs
    & $1$
    & $1$ \\
Optimization
    & Clip ratio
    & $0.20$
    & $0.20$ \\
Optimization
    & Entropy coefficient
    & $0.01$
    & $0.01$ \\
\midrule
PPO-specific
    & Discount factor $\gamma$
    & $0.99$
    & Not used \\
PPO-specific
    & GAE parameter $\lambda$
    & $0.95$
    & Not used \\
PPO-specific
    & Value-loss coefficient
    & $0.50$
    & Not used \\
\midrule
GRPO-specific
    & Group size
    & Not used
    & $8$ trajectories \\
GRPO-specific
    & Groups per policy-update stage
    & Not used
    & $4$ \\
GRPO-specific
    & Advantage-normalization $\epsilon$
    & Not used
    & $10^{-8}$ \\
GRPO-specific
    & Maximum gradient norm
    & --
    & $0.5$ \\
GRPO-specific
    & Explicit KL-penalty coefficient
    & Not used
    & $0.1$ \\
GRPO-specific
    & Initial $\log\sigma$
    & --
    & $-1$ \\
\midrule
Training
    & Correction bound $\delta_c$
    & $0.6$
    & $0.6$ \\
Training
    & Bidding BC warm-start steps
    & $10{,}000$
    & $10{,}000$ \\
Training
    & BC batch size
    & $256$
    & $256$ \\
Training
    & Outer rounds
    & $200$
    & $200$ \\
Training
    & Episodes per policy-update stage
    & $32$
    & $4\times8=32$ \\
Training
    & Episodes per outer round
    & $32$ bidding $+$ $32$ correction
    & $32$ bidding $+$ $32$ correction \\
Training
    & Total training episodes
    & $12{,}800$
    & $12{,}800$ \\
\midrule
Evaluation
    & Validation interval
    & Every $5$ rounds
    & Every $5$ rounds \\
Evaluation
    & Validation episodes
    & $64$
    & $64$ \\
Evaluation
    & Held-out test episodes
    & $128$
    & $128$ \\
Evaluation
    & Checkpoint criterion
    & Best validation score
    & Best validation score \\
\bottomrule
\end{tabular}
\caption{PPO, GRPO, and alternating dual-policy training
configurations used in the replay-based benchmark.  A dash indicates
an implementation detail that is not reported, whereas ``Not used''
indicates that the component is absent from the corresponding
algorithm.}
\label{tab:supp-optimization-offline}
\end{table*}

%% ============================================================
\subsection{D.2 Online Experiment Configuration}
\label{supp:impl-online}
%% ============================================================

\paragraph{Model architecture.}
In online environment, we use a substantially larger DT-style causal Transformer rather than the lightweight Transformer evaluated in the replay-based benchmark.   Rewards are used only by the RL optimizer during training and are not provided as policy inputs.  At decision tick $t$, each policy processes a causal sequence that interleaves historical state tokens with previous-action tokens and predicts the action for the current state.  The bidding and charge-correction policies are implemented as two independent causal Transformers without parameter sharing.  Each network has its own scalar action head.  The bidding output is mapped to $[0,20]$, whereas the correction output is constrained to $[-\delta_c,\delta_c]$ and is subsequently processed by a deployment feasibility filter that enforces payment and budget constraints.

The online deployed model has approximately $20.0$ million trainable parameters, making it substantially larger than the $515{,}878$-parameter dual-policy Transformer used in the replay-based benchmark.  This larger capacity is used to accommodate the greater heterogeneity and longer delivery histories in the online delivery data, which cover thousands of advertisers and more than one billion impression opportunities. 

The online system uses PPO as the policy optimizer with the same algorithmic structure as the offline setting (alternating leader--follower updates with behavioral-cloning warm-start).  Due to the larger data scale, the training loop runs over substantially more environment interactions.  Detailed online hyperparameters (learning rate, batch size, discount, GAE $\lambda$, etc.) are kept consistent with the offline configuration unless production-scale tuning dictates otherwise.

Online training runs on a single NVIDIA H100 GPU since the history replay limit the training process.  One complete training run takes approximately 12 hours wall-clock time.  The total model comprises $19{,}955{,}712$ trainable parameters (bidding and correction policies combined); the final checkpoint size is 76\,MB.  